\documentclass[letterpaper]{article}
\usepackage{aaai2027}
\usepackage[hyphens]{url}
\usepackage{graphicx}
\newcommand{\publicationurl}[1]{%
  \leavevmode
  \pdfstartlink attr {/Border [0 0 0]} user {%
    /Subtype /Link /A << /S /URI /URI (\detokenize{#1}) >>}%
  \url{#1}%
  \pdfendlink
}
\usepackage{natbib}
\usepackage{caption}
\usepackage{amsmath}
\usepackage{array}
\usepackage{booktabs}
\usepackage{multirow}

\usepackage{xcolor}

\definecolor{seanred}{HTML}{D62728}
\definecolor{ninagreen}{HTML}{2CA02C}
\definecolor{blue}{HTML}{1F77B4}
\definecolor{orange}{HTML}{FF7F0E}
\definecolor{darkgreen}{HTML}{006400}
\definecolor{purple}{HTML}{800080}
\definecolor{revisebrown}{HTML}{8B4513}

\newcommand{\revise}[1]{#1}
\newcommand{\reviewedit}[1]{#1}

\newcommand{\systemname}{Safe Synthesizer}

\providecommand{\generationGapTableFont}{\small}
\providecommand{\generationGapTableColSep}{4pt}

\providecommand{\timeMMDTSTRTableFont}{\small}

\title{NeMo Safe Synthesizer: Multimodal Synthetic Time Series Generation for Sensitive Data}

\author{
Sean T. Yang,
Nina Xu,
Marjan Emadi,
Alexa Haushalter,\\
Aaron Gonzales,
Matthew Kornfield,
Kendrick Boyd,
Maarten Van Segbroeck
}
\affiliations{
NVIDIA Corporation, 2788 San Tomas Expressway, Santa Clara, CA 95051, USA\\
\{seayang, ninaxu, memadi, ahaushalter, aagonzales, mkornfield, kendrickb, mvansegbroec\}@nvidia.com
}

\begin{document}
\maketitle
\begin{abstract}
Sequential datasets that combine structured events and natural language support 
industrial forecasting, workflow modeling, and agentic AI, but sensitive content 
often prevents their reuse. We present NeMo Safe Synthesizer, an open-source 
library for generating ordered mixed-type records under a shared schema. 
It jointly models numeric, categorical, and free-form text fields, preserves within-entity 
order, and supports training and generation in customer-managed environments. 
Because customer use cases involve sensitive data, the associated datasets and evaluation 
outcomes are confidential. We therefore use two public datasets to provide reproducible 
evidence of technical performance and the intended application workflow. 
TimeMMD evaluates forecasting utility across diverse real-world domains, while the 
Action-Based Conversations Dataset (ABCD) demonstrates how practitioners can transform 
sensitive sequential data into synthetic training data for downstream model development. 
On TimeMMD, Safe Synthesizer provides the best synthetic-data utility in nine of ten 
domain-region series and across all three forecasters. Mixed-type generation 
also outperforms the numeric-only ablation in nine series and for every forecaster. On 
ABCD, models trained only on synthetic conversations retain 90.4\% of combined downstream 
utility. The privacy audit finds no exact replay of a complete training conversation, 
and model sweeps expose distinct privacy--utility operating points. Targeted synthetic 
enrichment improves downstream utility in all 12 action-state-tracking and 11 of 12 
cascading-dialogue conditions. These results demonstrate the feasibility of 
generating useful mixed-type sequential data from sensitive records while balancing 
utility, privacy exposure, and deployment constraints.
\end{abstract}

\section{Introduction}
\label{sec:introduction}

Sensitive industrial histories increasingly combine structured measurements,
free-form text, and ordered state changes. Across independent NVIDIA engagements
in telecommunications, financial services, and manufacturing, we repeatedly
encountered recurring need for synthetic data of this form. Customer-facing and agentic
systems produce similar traces by pairing dialogue with intents, actions, and
values. These records support modeling and evaluation but are difficult to reuse
because they can expose personal information and proprietary processes.
Practitioners therefore need synthetic data that preserve order and cross-field
relationships without routine access to source records.

Existing methods address parts of this requirement, but their capabilities
remain divided. Numeric time-series (TS) generators such as
TimeGAN~\citep{yoon2019timegan}, Diffusion-TS~\citep{yuan2024diffusionts},
DoppelGANger~\citep{lin2020doppelganger},
TimeWeaver~\citep{narasimhan2024timeweaver}, TimeDP~\citep{huang2025timedp},
BRIDGE~\citep{li2025bridge}, and SDForger~\citep{rousseau2025sdforger}
preserve temporal dynamics but generally emit numeric trajectories rather than
complete mixed-type records. Mixed-type tabular generators such as
GReaT~\citep{borisov2023great}, TabDDPM~\citep{kotelnikov2023tabddpm},
TabDLM~\citep{cai2026tabdlm}, TabSyn~\citep{zhang2024tabsyn}, and
STaSy~\citep{kim2023stasy} can synthesize heterogeneous rows, and TabDLM
additionally handles free-form text. \reviewedit{These methods typically model rows independently, without preserving within-entity order.}
TabDiT~\citep{garuti2025tabdit} and
TimeAutoDiff~\citep{suh2024timeautodiff} add sequential numeric and categorical
generation, but neither generates a free-form text field as part of each output
row. TimeMMD~\citep{liu2024timemmd} supports multimodal forecasting on real
histories. Time-LLM~\citep{jin2024timellm} and ChatTS~\citep{xie2025chatts}
also analyze supplied time series rather than generate complete synthetic
replacements. The remaining gap is ordered mixed-type
generation spanning numeric, categorical, and free-form text fields.

\begin{table*}[t]
\centering
\generationGapTableFont
\setlength{\tabcolsep}{\generationGapTableColSep}
\scalebox{0.92}{%
\begin{tabular}{
>{\raggedright\arraybackslash}p{0.23\textwidth}
>{\raggedright\arraybackslash}p{0.32\textwidth}
>{\raggedright\arraybackslash}p{0.32\textwidth}}
\toprule
 & \textbf{Ordered sequential generation} &
\textbf{Row-independent or relational generation} \\
\midrule
\textbf{Free-form text output with numeric and categorical fields}
& \textbf{\systemname{} (ours)}
& GReaT, TabDLM \\
\midrule
\textbf{No generated free-form text}
& TabDiT, TimeAutoDiff, TimeGAN, Diffusion-TS, DoppelGANger, TimeWeaver,
  TimeDP, BRIDGE, SDForger
& TabDDPM, TabSyn, STaSy \\
\bottomrule
\end{tabular}}
\caption{Representative synthetic-data methods by output type and ordering.
Free-form text denotes generated row content rather than prompts, labels,
conditioning inputs, or textualized numeric values. \systemname{} is the only listed method that is open source and combines ordered generation with numeric, categorical, and free-form text.}
\label{tab:generation_gap}
\end{table*}

NeMo \systemname{}\footnote{%
\ifdefined\camerareadyversion
Source code and the supplementary appendix are available at
\publicationurl{https://github.com/NVIDIA-NeMo/Safe-Synthesizer/blob/main/publications/README.md}.
\else
Source code is available at \publicationurl{https://github.com/NVIDIA-NeMo/Safe-Synthesizer}.
\fi}
\reviewedit{initially generated tabular records without modeling within-group order.} Recurring customer requests
motivated grouped, order-preserving generation. The library serializes
mixed-type rows under a shared schema, trains within entity boundaries and
order, and generates validated continuations per group. Keeping numeric,
categorical, and text fields in one autoregressive context makes it the only
representative open-source method in Table~\ref{tab:generation_gap} with
within-group ordering and all three output types. The library can run in
customer-controlled Linux environments. A publicly reported telecommunications
application~\citep{softbank2026synthetic} uses this sequential capability to generate 
synthetic data from network operational and quality metrics 
and base-station configurations for a domain foundation model, with privacy and 
downstream task evaluation.

Current work also includes evaluations and exploratory engagements in
financial services, telecommunications, and manufacturing processes. A
telecommunications organization has run the library and is continuing its
evaluation with technical support. A financial-services organization is trying
the library directly, while other engagements remain at the discussion stage.
For manufacturing, an internal team is developing a reusable blueprint with
data supplied by multiple external manufacturers. 
Over the past three months, telemetry for the sequential capability of NeMo \systemname{} recorded more
than 374 unique executions after excluding experiments run by the development
team. Jobs completed with a 92.8\% success rate and produced 2.6 million records. 

Customer datasets and outcomes are generally confidential, and customer engagements are progressing toward integrating the new sequential mixed-type capability into production pipelines. We therefore use public data to provide reproducible evidence. TimeMMD~\citep{liu2024timemmd}, which aligns numerical time series with text across ten domain-region series, serves as a benchmark for comparing \systemname{} with SDForger~\citep{rousseau2025sdforger} and GReaT~\citep{borisov2023great}. We also compare mixed-type generation with a numeric-only ablation to assess whether textual context improves synthetic-data forecasting utility.

We then use ABCD~\citep{chen2021abcd}, which contains 10,042 customer-service conversations paired with actions and workflow state. This combination of dialogue, structured state, and ordered actions represents an increasingly common industrial data pattern for developing agentic AI systems. This case study demonstrates how an organization could replace a sensitive training corpus with synthetic conversations while preserving downstream utility. We evaluate privacy--utility operating points to inform configuration choices, targeted label enrichment to support underrepresented workflows, and an execution profile to characterize practical runtime and resource requirements.

Our contributions are as follows.
\begin{itemize}
    \item We formulate the problem of ordered mixed-type generation from
    recurring industry requirements.
    \item We extend the open-source NeMo \systemname{} library to grouped,
    order-preserving generation under a shared schema on customer-controlled
    GPUs.
    \item We evaluate mixed-type sequential generation on TimeMMD, 
    comparing Safe Synthesizer with existing synthesizers and measuring the 
    forecasting utility of complete mixed-type data versus numeric-only data.
    \item We present an industry-motivated ABCD case study that demonstrates how
    synthetic conversations can support downstream model development without
    direct access to the source corpus. The study covers synthetic-only utility,
    privacy--utility configuration, targeted enrichment of underrepresented
    workflows, and an execution profile.
\end{itemize}

\begin{figure*}[t]
\centering
\includegraphics[width=\textwidth]{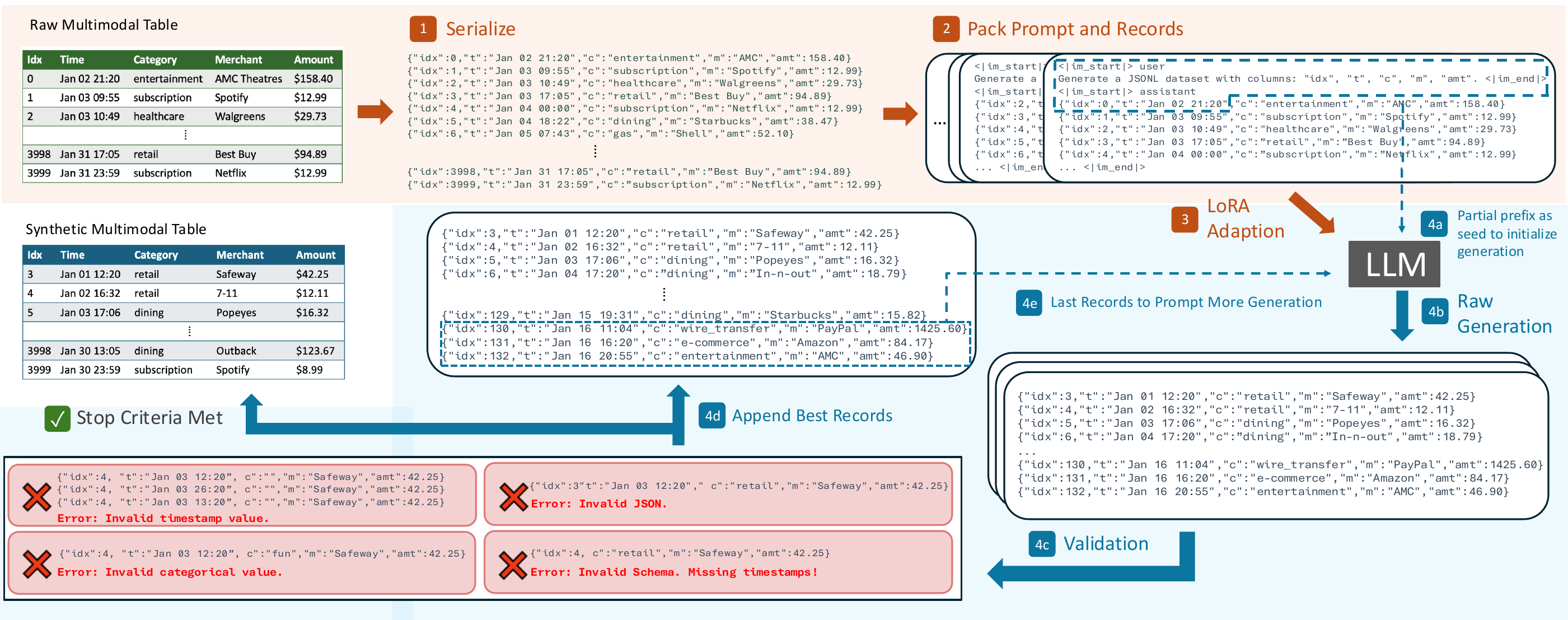}
\caption{\systemname{} pipeline. Schema-guided serialization and group-ordered LoRA adaptation support seeded continuation. Validators screen each continuation before accepted records become context for the next generation step.}
\label{fig:method-pipeline}
\end{figure*}

\section{Method}
\label{sec:method}

\systemname{} is an open-source synthetic-data library \reviewedit{for} ordered
mixed-type tables, including time-indexed series and event-indexed workflows.
\revise{The input is a long-format table with one row per time or sequence index,
optionally grouped by \reviewedit{entity (e.g., patient, account, or device)}. The output
preserves the \reviewedit{input fields} and compatible group-index structure.}

\revise{\systemname{} \reviewedit{has} four stages (Figure~\ref{fig:method-pipeline}): (1) Serialize mixed-type rows
into \reviewedit{JSONL} under a schema prompt, (2) Pack chronological training examples
within each group, (3) Fine-tune a pretrained causal language model, and (4) \reviewedit{Generate groups from partial-record prefixes, continuing from accepted synthetic history.}} Schema and temporal validators
filter \reviewedit{generated records}. \reviewedit{The method enables language models to synthesize ordered, mixed-type temporal records.}

\paragraph{Problem Setting}
Let \revise{$D_{\mathrm{train}}=\{r_{g,t}\}$} be a long-format table containing
\revise{one row for group $g$ at timestamp $t$. Each row $r_{g,t}$ is a
schema-governed record with fields $(v_1,\ldots,v_m)$, where fields may be
numeric, categorical, or text. The schema $S$ specifies field names,
field types, required values, and the serialized output format.} Given
\revise{$D_{\mathrm{train}}$ and $S$}, the goal is to generate a synthetic table
$\tilde{D}_{\mathrm{train}}$ with the same \reviewedit{fields} and compatible
group-time structure. The synthetic table should be useful for downstream tasks
evaluated on held-out real data while mitigating the risk of exposing \reviewedit{training rows}.

This setting differs from standard TS generation because the output extends
beyond a numeric tensor. \revise{A group is one ordered sequence, and \reviewedit{the pipeline supports an ungrouped sequence} by assigning it an internal
group identifier.} It supports both time series and ordered workflows. An
ordered workflow is a natural generalization of a time series in which sequence
order is observed even when elapsed time or regular intervals are unavailable.
\reviewedit{Unlike row-independent tabular synthesis, this setting preserves within-group order.}
Generated records must remain valid within each group, follow the
index progression, and preserve sequential dependencies.

\subsection{Schema-Guided Row Serialization}

\systemname{} casts row generation as \revise{schema-guided} text generation. A
\revise{schema prompt is a short natural-language instruction with a JSON format specification
that defines the fields and output format.} Each record is serialized as one
JSON object per line.
During fine-tuning, the schema prompt is prepended to each example and masked
from the loss, so the model predicts record content rather than the prompt.
The complete-row JSON representation gives numeric, categorical, and free-form
text fields one consistent syntax and places them in the same autoregressive
context. \revise{The fixed schema order gives the causal language model a stable
record format for learning cross-field relationships and continuations, while
schema validation restores a usable table.}

\subsection{TS-Aware Training Examples}

To maintain temporal structure, \systemname{} keeps
records within one group and preserves timestamp order. A training example has
the form
\[
  \revise{x_{g,t,k} = [p_S, r_{g,t}, r_{g,t+1}, \ldots, r_{g,t+k}]},
\]
where \revise{$p_S$ is the schema prompt and $k$ is chosen so the serialized
example fits both the model context window and the configured maximum records
per example.} If a group exceeds the context window, it is split into consecutive
segments rather than mixed with another group. Crossing a group boundary would
create an artificial transition between unrelated entities. The assembler flushes an example
when the next row would cross a group boundary, exceed the token budget, or
exceed the configured per-example sequence limit.

\reviewedit{Training on consecutive records exposes temporal transitions and how fields change together.}
Preprocessing places the group and timestamp columns first in the
serialized schema and training examples. This ordering allows generation to
begin with known identity and time fields while leaving the remaining fields
for the model.

\subsection{\revise{Model Fine-Tuning}}

\systemname{} adapts a pretrained causal language model with
\revise{LoRA~\citep{hu2022lora} parameter-efficient fine-tuning.} The model uses the standard
\revise{GPT-2 next-token prediction objective~\citep{radford2019language}}
over serialized tokens, which specializes
the adapter to the record distribution and temporal transitions in the training
split. \revise{Let $z_1,\ldots,z_N$ be the tokenized
form of $x_{g,t,k}$ and let $\mathcal{R}$ index tokens belonging to serialized
records rather than the schema prompt. The training loss is}
\[
\revise{
  \mathcal{L}(\theta) =
  - \sum_{i \in \mathcal{R}} \log p_{\theta}(z_i \mid z_{<i}).
}
\]

\subsection{Group-Wise Generation and Validation}

Generation proceeds independently for each group. To initialize a
stream (4a in Figure~\ref{fig:method-pipeline}), the pipeline constructs an
incomplete JSON record containing the group identifier, the configured start
timestamp when applicable, and the opening quote of the next schema field. The
partial record follows the field order and token boundary used during training,
but it contains no real training rows. The model completes the first record and
may emit additional rows. Before parsing the first completion, the pipeline
prepends the partial prefix so candidates can be validated as complete records.
Prefilling with complete real records would occupy the first requested positions 
and leave them unchanged rather than replace them with synthetic records. 
The partial-record prefix avoids this direct reuse, generates a complete synthetic 
sequence over the requested index range, and provides a path toward future 
conditional prefixes. 
After each decoding attempt, schema-level checks screen candidates and the
pipeline ranks them by valid row count. These checks (4c) reject malformed JSON,
missing required fields, and invalid categorical values. The generator appends
the best valid continuation to the group (4d). The prefix is then
replaced by a rolling history of the most recent accepted synthetic records.
The history length is configurable and is set to three records in our
experiments. Development tests on sequences of roughly 100 records found that
three provided the strongest performance among the evaluated values while
leaving context capacity for newly generated rows. Longer sequences may benefit
from a longer history. The generator uses this history to continue generation
(4e). Consecutive
prompts overlap through the accepted tail of the previous prompt, which provides
local temporal context while keeping only newly accepted rows in the synthetic
output. When all groups reach the requested stop timestamp, the pipeline returns
the accepted records as a group-ordered synthetic table.


\section{Benchmark Validation}
\label{sec:experiment}

We first evaluate whether \systemname{} can generate complete mixed-type training tables that retain utility on held-out real data. TimeMMD~\citep{liu2024timemmd} contains long-format temporal records from ten domain-region series with numeric measurements and paired text. For each series, a generator is trained on the official real training split and produces a synthetic replacement. We train DLinear~\citep{zeng2023dlinear}, Reformer~\citep{kitaev2020reformer}, and iTransformer~\citep{liu2024itransformer} on either the real or synthetic split and evaluate every model on the held-out real test set. These forecasters span linear and attention-based architectures, allowing us to assess whether synthetic-data utility generalizes beyond a particular downstream model.

\reviewedit{We measure utility as the ratio of train-on-synthetic, test-on-real (TSTR) forecasting error to train-on-real, test-on-real (TRTR) forecasting error. All methods, including numeric-only methods, use the same TRTR baseline trained on real numeric and text data.} A ratio of one indicates parity with real training, while lower values indicate better forecasting utility. Results are averaged across five trials. All training sources use the same data splits, normalization, and domain-specific forecasting settings. \reviewedit{Forecasters use both numeric values and text for full \systemname{} and GReaT, but only numeric values for SDForger and the numeric-only ablation, during both training and testing.} Appendix~\ref{app:timemmd-generation-details} has more implementation details.

We compare \systemname{} with SDForger~\citep{rousseau2025sdforger}, which generates numeric time series using a language model, and GReaT~\citep{borisov2023great}, which generates mixed-type rows without explicitly modeling temporal order. We also include a numeric-only \systemname{} ablation to assess the value of generating the complete mixed-type schema. TabDiT~\citep{garuti2025tabdit} and TimeAutoDiff~\citep{suh2024timeautodiff} support numeric and categorical TS generation, but neither generates free-form text for TimeMMD.

\begin{table}[t]
    \centering
    \timeMMDTSTRTableFont
    \setlength{\tabcolsep}{2pt}
    \renewcommand{\arraystretch}{0.94}
    \scalebox{0.9}{%
    \begin{tabular}{lrrrr}
    \toprule
    Group & \shortstack{Safe\\Synthesizer} & \shortstack{Safe\\Synth.-Num} & SDForger & GReaT \\
    \midrule
    \specialrule{1.0pt}{2pt}{2pt}
    \multicolumn{5}{c}{\textbf{TimeMMD series}} \\
    \specialrule{1.0pt}{2pt}{2pt}
    Agriculture & 1.10 & 1.08 & \textbf{1.05} & 3.80 \\
    Climate & \textbf{1.04} & 1.09 & 1.49 & 1.35 \\
    Economy & \textbf{1.01} & 1.36 & 1.52 & 5.28 \\
    Energy & \textbf{1.00} & 1.29 & 1.16 & 2.95 \\
    Environment & \textbf{0.96} & 1.03 & 1.54 & 1.56 \\
    Health\_AFR & \textbf{0.98} & 1.23 & 3.22 & 1.03 \\
    Health\_US & \textbf{1.18} & 1.34 & 1.35 & 1.44 \\
    Security & \textbf{1.02} & 1.13 & 1.16 & 1.07 \\
    SocialGood & \textbf{1.12} & 1.13 & 1.34 & 1.40 \\
    Traffic & \textbf{2.27} & 2.30 & 2.57 & 7.11 \\
    \specialrule{1.0pt}{2pt}{2pt}
    \multicolumn{5}{c}{\textbf{Downstream forecaster}} \\
    \specialrule{1.0pt}{2pt}{2pt}
    DLinear & \textbf{0.98} & 1.04 & 1.18 & 1.34 \\
    Reformer & \textbf{1.36} & 1.73 & 2.15 & 4.19 \\
    iTransformer & \textbf{1.09} & 1.21 & 1.41 & 1.49 \\
    \bottomrule
    \end{tabular}}
    \caption{TimeMMD synthetic-to-real ratios aggregated by series and
    forecaster. \reviewedit{All ratios use the Real reference with mixed-type inputs.} Lower is better, and 1.0 denotes parity with real training.
    \textit{Safe Synth.-Num} is the numeric-only ablation. Bold marks the best
    synthetic generator per row.}
    \label{tab:timemmd_target_over_real}
    \end{table}

Table~\ref{tab:timemmd_target_over_real} shows that \systemname{} provides the strongest overall synthetic-data utility, achieving the best ratio in nine of ten domain-region series and across all three downstream forecasters. \reviewedit{The complete mixed-type pipeline also outperforms the numeric-only alternative in nine of ten series and in the aggregates for all three forecasters.}

We further evaluate the text fidelity and memorization of the generated data. The text analysis measures whether generated content is substantive, consistent with its domain, and aligned with the accompanying numeric state. The memorization analysis tests for exact and near-text copies, duplicated rows and temporal windows, and membership-inference signals at the text and record levels. We find no exact row, window, or near-text copies, while membership-inference signals remain lower than those of the closest evaluated temporal baseline. These results indicate that \systemname{} retains downstream utility while generating complete mixed-type records with low observed copying risk under the evaluated protocol. Appendix~\ref{app:timemmd-audit-metrics} defines the metrics, and
Appendix~\ref{app:timemmd-audit-results} reports the detailed results.

\section{Emerging Application Case Study}
\label{sec:abcd-case-study}
Customer-facing and agentic AI systems increasingly produce ordered traces that combine natural language with states, actions, and values. These traces can support automation and decision assistance, but reusing them for model development may expose sensitive information or internal operating procedures. This section demonstrates an industry-oriented workflow for using \systemname{} to replace such source data with synthetic training records. Using the Action-Based Conversations Dataset (ABCD)~\citep{chen2021abcd} as a public proxy, we train downstream models entirely on synthetic data, examine configurable privacy--utility trade-offs, and test targeted enrichment of underrepresented workflows. We also report training and generation requirements as an implementation reference for practitioners.

\subsection{ABCD Workflow Data and Evaluation}

ABCD contains 10,042 human-to-human conversations across 55 online-retail intents and policy subflows. Each conversation aligns customer and agent utterances with ordered actions and values, recording workflow order rather than elapsed time. We considered corpora and benchmarks emphasizing broad service schemas~\citep{rastogi2020schema}, explicit task-flow schemas~\citep{mosig2020star}, executable dialogue programs~\citep{andreas2020task}, stateful tool-use evaluation~\citep{lu2025toolsandbox}, and dynamic tool--agent--user interaction~\citep{yao2024tau}. We selected ABCD because it combines natural human-to-human dialogue with policy-constrained action sequences, aligned workflow annotations, and defined downstream tasks across more than 10,000 dialogues, making it a suitable testbed for mixed-type sequential synthesis.

Downstream tasks are Action State Tracking (AST), which predicts the next action and value, and Cascading Dialogue Success (CDS), which jointly evaluates intent, next step, action, value, and response retrieval. We train the same T5-Small implementation~\citep{elhattami2023workflow} on either real or synthetic data and evaluate it on the untouched test split. Synthetic conditions contain no real training rows. The final synthetic corpus includes all accepted schema-valid records without additional post-generation filtering. Appendix~\ref{app:abcd-details} provides full implementation details.

\reviewedit{On one NVIDIA H100 80GB GPU with 16 CPU cores and 128GB RAM, training one LoRA adapter on 352,868 input records takes 38.9 minutes (151.2 input rows/s), and generation produces 176,637 rows in 28.2 minutes (104.5 generated rows/s): about 67 minutes total. Internal checks for schema conformance, missing required fields, and invalid categorical values report a 92.09\% valid-record fraction.}

\subsection{\reviewedit{Utility and Privacy}}
\reviewedit{Table~\ref{tab:abcd-default-utility-privacy} compares downstream utility and privacy between the default \systemname{} setting and real-data training.} The privacy audit covers full-dialogue reuse, rare-entity replay, linked relationships, and a membership-inference attack (MIA) at the row and conversation levels. Appendix~\ref{app:abcd-enrichment-eval} describes the downstream evaluation protocol, while Appendix~\ref{app:abcd-replay-audit} include implementation details for the replay and membership-inference audits.

The default \systemname{} setting retains 90.4\% of the equally weighted AST joint and CDS cascading utility of real-data training. \reviewedit{Separately, it retains 95.4\% of real-data AST joint accuracy and 85.4\% of real-data CDS cascading success.} Across the nine reported AST and CDS measures, synthetic-only training remains within 0.00--4.02 percentage points of real-only training. The full-dialogue audit finds no exact copy of a complete training conversation. Row-level MIA remains near chance, while conversation-level MIA shows modest separation between members and non-members. The entity audits identify a small amount of exact rare-entity replay and linked entity relationships. For context, we normalize utility to training on real data and treat direct reuse of those records as full exposure. Using no training data avoids source exposure but provides no utility.

\begin{table}[!t]
    \centering
    \begingroup
    \small
    \setlength{\tabcolsep}{2pt}
    \scalebox{0.85}{%
    \begin{tabular}{>{\raggedright\arraybackslash}p{0.47\columnwidth}
                    >{\raggedleft\arraybackslash}p{0.20\columnwidth}
                    >{\raggedleft\arraybackslash}p{0.25\columnwidth}}
    \toprule
    \textbf{Measure} & \textbf{Real ABCD} & \textbf{\systemname{}} \\
    \midrule
    \multicolumn{3}{l}{\textbf{Utility (\%, mean $\pm$ standard deviation)}} \\
    AST action & $85.03 \pm 0.15$ & $82.81 \pm 0.18$ \\
    AST value & $83.19 \pm 0.24$ & $79.75 \pm 0.15$ \\
    AST joint & $80.13 \pm 0.16$ & $76.46 \pm 0.08$ \\
    CDS intent & $85.77 \pm 0.08$ & $82.33 \pm 0.29$ \\
    CDS next step & $97.36 \pm 0.01$ & $97.36 \pm 0.02$ \\
    CDS action & $84.87 \pm 0.13$ & $83.13 \pm 0.12$ \\
    CDS value & $65.09 \pm 0.27$ & $61.07 \pm 0.19$ \\
    CDS Recall@1 & $26.24 \pm 0.15$ & $22.85 \pm 0.20$ \\
    CDS cascading & $12.71 \pm 0.04$ & $10.86 \pm 0.11$ \\
    Combined utility retained & $100.0$ & $90.4$ \\
    \midrule
    \multicolumn{3}{l}{\textbf{Privacy audit}} \\
    Row-level MIA AUC & N/A & $0.501 \pm 0.0057$ \\
    Conversation-level MIA AUC & N/A & $0.546 \pm 0.0220$ \\
    Full-dialogue replay (\%) & $100.0^{\dagger}$ & $0.00$ \\
    Rare-entity replay (\%) & $100.0^{\dagger}$ & $3.30 \pm 0.34$ \\
    Linked-dialogue replay (\%) & $100.0^{\dagger}$ & $2.60 \pm 0.36$ \\
    \bottomrule
    \end{tabular}}
    \endgroup
    \caption{\systemname{} utility and privacy on ABCD. Combined utility
    retained equally weights normalized AST joint and CDS cascading. Lower replay
    rates are better. For MIA, AUC values closer to $0.5$ indicate chance-level
    \reviewedit{separation between training members and held-out nonmembers}. 
    $^{\dagger}$The real-data privacy entries represent the conceptual full exposure associated with directly reusing the original records.}
    \label{tab:abcd-default-utility-privacy}
    \end{table}

\paragraph{In-context learning sanity check}
Because it is unknown whether ABCD appeared in the SmolLM3-3B~\citep{huggingface2025smollm3} pretraining corpus, we test whether the base model can generate useful ABCD workflow data through in-context learning without adapter training. We generate complete corpora using zero, one, or four full conversations as demonstrations. The strongest condition, one-shot generation, retains 14.99\% combined utility, compared with 90.4\% after adapter training. Demonstrations improve intent and next-step prediction, but action values are often absent from the preceding dialogue, workflow transitions repeat, and some conversations change intent. These findings indicate that the base model does not reliably encode the ABCD workflow and motivate adapter training for context-conditioned actions and values. Appendix~\ref{app:abcd-icl} reports the complete per-task results and demonstration setup.

\subsection{Privacy--Utility Operating Points}
We then study how training and generation choices affect the balance between downstream utility and direct-replay exposure. We evaluate 12 SmolLM3-3B settings that vary learning rate, LoRA rank, weight decay, training epochs, and generation temperature. We also evaluate the default SmolLM3-3B configuration and Mistral-7B~\citep{jiang2023mistral} to demonstrate that \systemname{} supports different backbone models. Utility retention equally weights normalized AST joint and CDS cascading. Linked-dialogue replay measures the fraction of synthetic dialogues that reproduce a rare-entity relationship from training. Appendix Table~\ref{tab:abcd-operating-point-sweep} provides the complete configurations and values.

\begin{figure}[!t]
    \centering
    \includegraphics[width=.8\columnwidth]{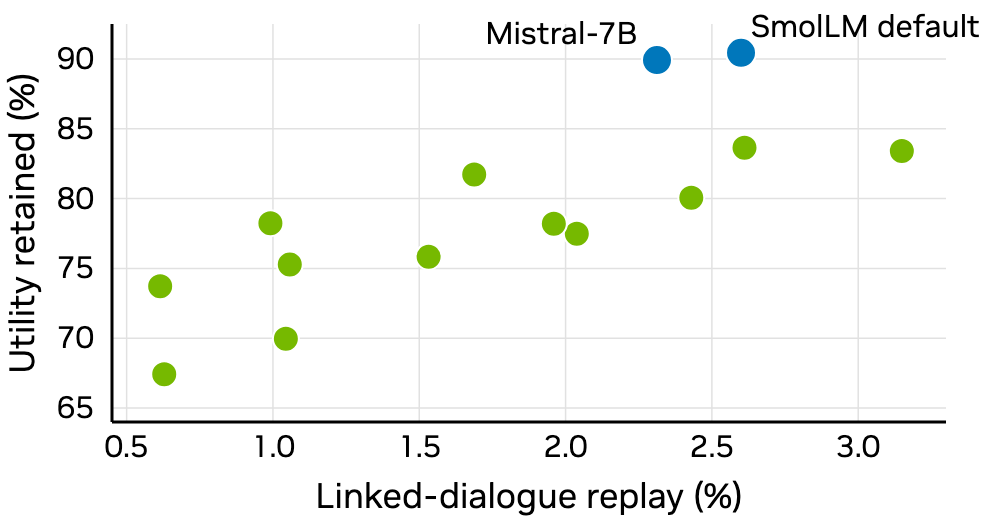}
    \caption{ABCD utility--exposure operating points. Higher utility and lower
    linked-dialogue replay are preferred. The settings provide distinct
    trade-offs for selection against task-specific thresholds.}
    \label{fig:abcd-privacy-utility}
\end{figure}

Figure~\ref{fig:abcd-privacy-utility} shows that utility retention ranges from 67.4\% to 83.6\% across the sweep, while linked-dialogue replay ranges from 0.61\% to 3.15\%. The default SmolLM3-3B and Mistral-7B configurations retain 90.4\% and 89.9\% utility with 2.60\% and 2.31\% linked-dialogue replay, respectively. The comparable Mistral-7B results demonstrate that \systemname{} supports different backbone models. Based on the observations here, practitioners should select configurations using task-specific utility and exposure thresholds.

\subsection{Targeted Label Enrichment}

Finally, we analyze how we could leverage synthetic generation to address label imbalance. For each configuration, we define low-support actions as those with fewer than 300 representable AST examples in the unaugmented synthetic corpus. We search a separate 300,000-row generated pool for novel occurrences of these actions and add the complete causal dialogue prefix through each selected action. As a sanity check, we compare generated enrichment with duplication that matches the added label exposure without introducing new dialogue contexts. Adding complete prefixes increases low-support action coverage while preserving the context needed to train action and value predictors. For the default setting, this procedure adds 4,160 prefixes and raises the aggregate share of the 11 targeted actions from 9.6\% to 21.4\% of AST training examples. Generating the \reviewedit{additional 300,258-row enrichment pool} takes 45.3 minutes at 110.5 rows per second on the same NVIDIA H100. Adapter training, base-corpus generation, and enrichment-pool generation take approximately 1 hour 54 minutes in total.

AST joint improves by 1.0\%--4.3\% in all 12 sweep settings. CDS cascading changes range from $-0.8\%$ to 5.0\%, with 11 of 12 settings improving. Enrichment also improves both measures for the SmolLM default and Mistral-7B references. Their AST joint gains are 1.27\% and 1.29\%, and their CDS cascading gains are 2.98\% and 1.67\%, respectively. After enrichment, the SmolLM default retains 92.3\% combined utility. In our matched-exposure sanity check, duplication yields lower mean performance than generated enrichment across all nine primary T5 metrics, suggesting that novel dialogue contexts make meaningful contributions.

\begin{figure}[!t]
    \centering
    \includegraphics[width=.8\columnwidth]{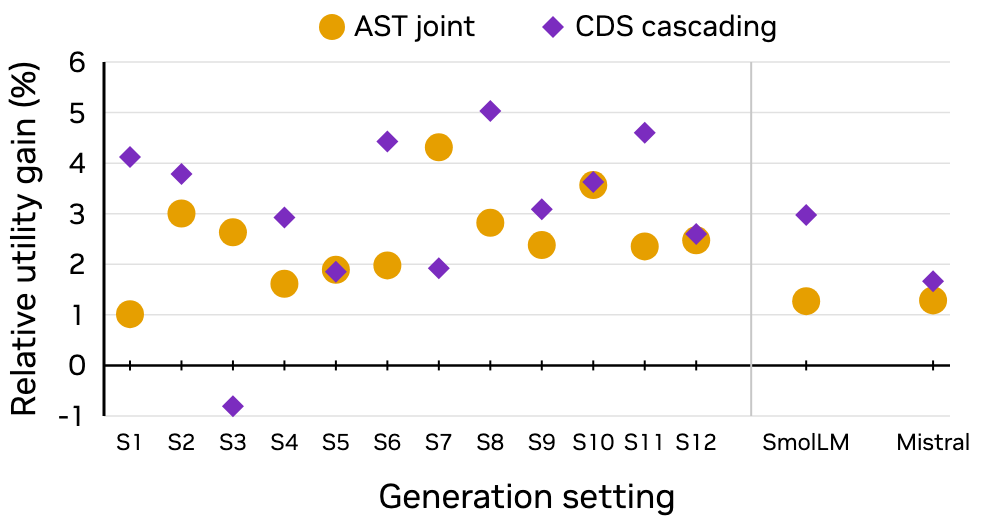}
    \caption{Relative T5-Small utility change after generated low-support
    enrichment. Values are relative to the unaugmented corpus. AST joint
    improves for every configuration, while CDS cascading improves for all but
    one.}
    \label{fig:abcd-enrichment}
\end{figure}

Overall, the ABCD case study demonstrates an end-to-end workflow for replacing sensitive conversational training data, selecting a privacy--utility operating point, and enriching low-support labels. The synthetic corpus retains most downstream utility and avoids complete-dialogue replay under the evaluated audit, while the MIA and entity results identify residual exposure that should inform configuration. This combination of utility evaluation, exposure auditing, and targeted enrichment provides practitioners with a concrete path for developing downstream models without distributing the original training corpus.

\section{Discussion and Conclusion}
\label{sec:discussion-conclusion}

We present \systemname{} as an emerging industrial application for generating mixed-type sequential data, an increasingly common data form in customer-facing and agentic AI systems. Our evidence combines a multi-domain benchmark, an industry-relevant end-to-end case study, and operational telemetry to assess technical performance, practical relevance, and operational feasibility. Table~\ref{tab:generation_gap} positions \systemname{} as the only listed open-source method that combines ordered numeric, categorical, and free-form text generation. It achieves the strongest TimeMMD forecasting utility in nine of ten series. On ABCD, synthetic-only training retains 90.4\% combined utility, which enrichment raises to 92.3\%, with no exact replay of a complete training dialogue under the evaluated audit. These results demonstrate that \systemname{} can retain downstream value while providing configurable utility--exposure trade-offs.

The public telecommunications deployment, ongoing evaluations in industries like financial services, telecommunications, and manufacturing, and telemetry of sequential capability extend the evidence beyond public datasets. Current customer engagements explore using synthetic data to support anomaly-detection development and enable sharing of datasets that cannot otherwise circulate. The telemetry records more than 374 unique executions and 2.6 million valid records from successful jobs over three months. This progression from benchmark validation to sector-specific evaluation and repeated batch execution provides a clear path toward integration into production workflows.

Future work will add conditional generation for scenario attributes, avoiding large generate-and-filter candidate pools. This control could support scenario libraries for stress testing and simulation. Cross-row, entity-consistent PII replacement during preprocessing will map recurring sensitive entities to consistent surrogates, with the goal of reducing residual replay while preserving sequence relationships. We will also evaluate the library's differential privacy option for grouped sequential generation, measuring how privacy budgets affect downstream utility, sequence fidelity, and training-data replay. \systemname{} offers a practical open-source foundation for converting sensitive mixed-type histories into reusable development data across industrial AI applications.
\clearpage
\section*{\reviewedit{Acknowledgments}}
\reviewedit{We thank the IAAI reviewers for their valuable feedback and constructive suggestions, which helped improve the clarity and presentation of this work.}

\bibliography{bib}
\clearpage
\clearpage
\appendix
\suppressfloats[t]
\section*{Appendix}

\noindent
The appendix provides supporting details for the TimeMMD evaluation in Appendix~\ref{app:timemmd-generation-details} and the ABCD case study in Appendix~\ref{app:abcd-details}.

\section{TimeMMD Evaluation Details}
\label{app:timemmd-generation-details}

Appendix~\ref{app:system-config} specifies the TimeMMD configuration and
generator-specific adaptations. Appendix~\ref{app:timemmd-audit-metrics}
defines the text-quality and memorization measures,
Appendix~\ref{app:timemmd-audit-results} reports the audit results, and
Appendix~\ref{app:timemmd-expanded} gives the absolute errors underlying the
main-text forecasting ratios.

\subsection{Configuration and Generator Adaptation}
\label{app:system-config}

Table~\ref{tab:system_config} lists the \systemname{} settings used for the
TimeMMD experiments. Table~\ref{tab:timemmd_adapter_choices} records the shared
forecasting contract and generator-specific postprocessing.

\begin{table}[!ht]
\centering
\small
\begin{tabular}{>{\raggedright\arraybackslash}p{0.32\columnwidth}>{\raggedright\arraybackslash}p{0.56\columnwidth}}
\toprule
Component & Setting \\
\midrule
Base model & SmolLM3-3B~\citep{huggingface2025smollm3} \\
Adapter & LoRA~\citep{hu2022lora} \\
LoRA rank & 32 \\
LoRA alpha & 32 \\
LoRA dropout & 0.0 \\
LoRA targets & \texttt{q\_proj}, \texttt{k\_proj}, \texttt{v\_proj}, \texttt{o\_proj} \\
Context Window & 12,288 tokens \\
Per-device batch size & 1 \\
Gradient accumulation & 8 \\
Learning rate & $5\times 10^{-4}$ \\
Scheduler & Cosine \\
Warmup ratio & 0.05 \\
Weight decay & 0.01 \\
Training sample budget & 50,000 input records by default \\
TS grouping & \texttt{group\_id} \\
Time ordering column & \texttt{t} \\
Generation temperature & 0.8 \\
Top-$p$ & 1.0 \\
Repetition penalty & 1.0 \\
Invalid-record threshold & 0.95 \\
Generation patience & 1 \\
Constrained JSON decoding & Disabled \\
TS fidelity check & Enabled \\
Differential privacy training & Disabled\\
\bottomrule
\end{tabular}
\caption{\systemname{} configuration used for TimeMMD.}
\label{tab:system_config}
\end{table}

The forecasting protocol uses GPT-2~\citep{radford2019language} as the frozen text encoder, search text as
the text source, a text lookback of eight records, and multimodal fusion whenever
text fields are available. Forecasting lookback is domain-specific. We use
8 months for monthly domains, 36 weeks for weekly domains, and 96 days for the
daily environment domain. The privacy audit uses the same window sizes.
The TSTR forecaster trains entirely on generated records. For postprocessing,
valid GReaT rows are mapped back to the training
calendar, monotonic time indices are restored, and derived history features are
recomputed before TSTR. SDForger is evaluated as numeric-only because it does not
generate text. After TimeMMD postprocessing, GReaT and \systemname{} use text
fields. These adaptations place all generators under the same downstream
forecasting contract while retaining their supported output types. \reviewedit{SDForger and the numeric-only \systemname{} ablation receive no text during training or testing. All synthetic-to-real ratios use the full Real reference; Real-Num is an additional control, not the denominator for numeric-only methods.}

\begin{table*}[t]
\centering
\small
\setlength{\tabcolsep}{5pt}
\begin{tabular}{
>{\raggedright\arraybackslash}p{0.15\textwidth}
>{\raggedright\arraybackslash}p{0.25\textwidth}
>{\raggedright\arraybackslash}p{0.24\textwidth}
>{\raggedright\arraybackslash}p{0.24\textwidth}}
\toprule
Adapter choice & \systemname{} & SDForger & GReaT \\
\midrule
Input fields & OT, $t$, group, text & OT only & OT, $t$, group, text \\
Output fields & OT, $t$, group, text & OT only & OT, $t$, group, text \\
Text handling & Generated & Not generated, text encoder disabled & Generated row-wise \\
Timestamp handling & Generated $t$, postprocessed to monotonic order & Calendar assigned from train metadata & Valid rows mapped to train calendar \\
Group handling & Preserved or generated group & Each generated window is one group & Collapsed to pseudo-series \\
Derived features & Prior history recomputed & Prior history recomputed per group & Prior history recomputed \\
\bottomrule
\end{tabular}
\caption{Postprocessing details for TimeMMD TSTR. All methods use the shared forecasting and evaluation protocol. OT is the forecast target value in the TimeMMD record.}
\label{tab:timemmd_adapter_choices}
\end{table*}

\subsection{Audit Definitions}
\label{app:timemmd-audit-metrics}

This subsection defines the auxiliary text-quality and record-memorization
metrics referenced in Section~\ref{sec:experiment}.

\paragraph{Text-quality metrics}
\begin{itemize}
    \item \textbf{Non-default text} is the fraction of cleaned text fields that
    are neither empty nor placeholder values.
    \item \textbf{Same-domain nearest-neighbor accuracy} embeds each generated
    text row with Sentence-BERT~\citep{reimers2019sentencebert} embeddings,
    retrieves the nearest real-train text, and tests for a TimeMMD domain match.
    \item \textbf{Text-state probe accuracy} bins the numeric target into
    domain-specific low, mid, and high states, builds real-train text centroids
    for each state, and checks whether generated text retrieves the state
    associated with its generated numeric value.
    \item \textbf{Near-copy rate} flags exact training-text matches,
    token-Jaccard overlap at least 0.9, or character-5-gram overlap at least
    0.9.
    \item \textbf{Text MIA AUC} uses embedding nearest-neighbor distance as the
    membership score. Values near 0.5 indicate chance-level separation.
\end{itemize}

\paragraph{Record memorization metrics}
\begin{itemize}
    \item \textbf{Row duplication} is the fraction of generated records that
    exactly match training records.
    \item \textbf{Window duplication} is the fraction of generated temporal
    windows that exactly match training windows.
    \item \textbf{Row train/test ratio} divides nearest-neighbor closeness to
    training rows by nearest-neighbor closeness to test rows. Values near one
    indicate no strong train-specific difference under this diagnostic.
    \item \textbf{Window train/test ratio} applies this ratio to windows.
    \item \textbf{Window MIA AUC} measures separation between train and
    non-train windows. Values near 0.5 indicate chance-level separation.
\end{itemize}

\subsection{Audit Results}
\label{app:timemmd-audit-results}

Table~\ref{tab:timemmd_text_audit} reports the text-quality audit, and
Table~\ref{tab:timemmd_privacy} reports the record-memorization audit.

\par\medskip\noindent
\begin{minipage}{\columnwidth}
    \centering
    \small
    \setlength{\tabcolsep}{2pt}
    \begin{tabular}{@{}lccc@{}}
    \toprule
    Text audit metric & Real train & \shortstack{Safe\\Synthesizer} & GReaT \\
    \midrule
    Non-default text $\uparrow$ & 0.875 & 0.769 & 0.980 \\
    Same-domain NN acc. $\uparrow$ & 0.996 & 0.996 & 0.933 \\
    Text-state probe acc. $\uparrow$ & 0.677 & 0.486 & 0.355 \\
    Text MIA AUC $\rightarrow 0.5$ & -- & 0.548 & 0.562 \\
    Near-copy rate $\downarrow$ & -- & 0.000 & 0.000 \\
    \bottomrule
    \end{tabular}
    \captionof{table}{Text quality audit on TimeMMD. Arrows indicate the preferred
    direction, and MIA AUC values closer to 0.5 indicate weaker separation.}
    \label{tab:timemmd_text_audit}
\end{minipage}
\par\medskip

Table~\ref{tab:timemmd_text_audit} shows that GReaT has higher non-default text
coverage, while \systemname{} has higher same-domain nearest-neighbor accuracy
(0.996 versus 0.933) and text-state probe accuracy (0.486 versus 0.355).
Neither generator produces an exact or near-text copy under the evaluated
thresholds. \systemname{} also has the lower text MIA AUC (0.548 versus 0.562).

\par\medskip\noindent
\begin{minipage}{\columnwidth}
    \centering
    \small
    \setlength{\tabcolsep}{2pt}
    \begin{tabular}{@{}lcccc@{}}
    \toprule
    Metric & Target & \shortstack{Safe\\Synthesizer} & SDForger & GReaT \\
    \midrule
    Row duplication & Ideally 0 & 0.00 & 0.00 & 0.00 \\
    Window duplication & Ideally 0 & 0.00 & 0.00 & N/A \\
    Row train/test ratio & Near 1 & 1.43 & 1.62 & 1.62 \\
    Window train/test ratio & Near 1 & 0.59 & 0.53 & N/A \\
    Window MIA AUC & Near 0.5 & 0.63 & 0.68 & N/A \\
    \bottomrule
    \end{tabular}
    \captionof{table}{Record-exposure diagnostics on TimeMMD synthetic outputs.
    GReaT window metrics are N/A because it samples rows independently without
    temporal continuations.}
    \label{tab:timemmd_privacy}
\end{minipage}
\par\medskip

Table~\ref{tab:timemmd_privacy} finds no exact row duplication for any generator
and no exact window duplication for the generators with temporal output.
Among those generators, \systemname{} has the row and window train/test ratios
closest to one and the lower window MIA AUC. GReaT samples rows independently,
so its native output has no temporal windows and the corresponding metrics are
reported as N/A.

\subsection{Expanded Forecasting Results}
\label{app:timemmd-expanded}

Table~\ref{tab:timemmd_norm_mse_domain_model} reports the absolute NMSE values
behind the synthetic-to-real ratios in Table~\ref{tab:timemmd_target_over_real}.
It separates the real training reference, the real numeric-only control, and
each synthetic generator. \systemname{} has the lowest synthetic NMSE in nine
of ten rows. 

\begin{table*}[t]
    \centering
    \small
    \setlength{\tabcolsep}{3pt}
    \begin{tabular}{lcc!{\vrule width 1.2pt}cccc}
    \toprule
    Group & Real & Real-Num & \systemname & Safe-Num & SDForger & GReaT \\
    \midrule
    Agriculture & 0.818 $\pm$ 0.748 & 0.774 $\pm$ 0.793 & 0.956 $\pm$ 0.386 & 0.886 $\pm$ 0.428 & \textbf{0.860 $\pm$ 0.905} & 3.111 $\pm$ 3.770 \\
    Climate & 1.077 $\pm$ 0.280 & 1.128 $\pm$ 0.294 & \textbf{1.141 $\pm$ 0.276} & 1.174 $\pm$ 0.337 & 1.608 $\pm$ 0.652 & 1.449 $\pm$ 0.261 \\
    Economy & 0.406 $\pm$ 0.207 & 0.407 $\pm$ 0.209 & \textbf{0.394 $\pm$ 0.188} & 0.552 $\pm$ 0.237 & 0.617 $\pm$ 0.446 & 2.143 $\pm$ 2.575 \\
    Energy & 0.327 $\pm$ 0.140 & 0.328 $\pm$ 0.143 & \textbf{0.324 $\pm$ 0.125} & 0.421 $\pm$ 0.132 & 0.380 $\pm$ 0.223 & 0.965 $\pm$ 0.731 \\
    Environment & 0.372 $\pm$ 0.080 & 0.424 $\pm$ 0.137 & \textbf{0.379 $\pm$ 0.031} & 0.383 $\pm$ 0.074 & 0.572 $\pm$ 0.220 & 0.579 $\pm$ 0.183 \\
    Health\_AFR & 0.018 $\pm$ 0.0053 & 0.015 $\pm$ 0.0067 & \textbf{0.017 $\pm$ 0.004} & 0.022 $\pm$ 0.0046 & 0.058 $\pm$ 0.070 & 0.0185 $\pm$ 0.0062 \\
    Health\_US & 1.599 $\pm$ 0.264 & 1.675 $\pm$ 0.198 & \textbf{1.965 $\pm$ 0.327} & 2.142 $\pm$ 0.156 & 2.166 $\pm$ 0.387 & 2.296 $\pm$ 0.285 \\
    Security & 80.68 $\pm$ 8.261 & 82.37 $\pm$ 7.543 & \textbf{81.88 $\pm$ 8.384} & 91.499 $\pm$ 17.988 & 93.71 $\pm$ 15.45 & 86.10 $\pm$ 16.26 \\
    SocialGood & 0.947 $\pm$ 0.097 & 1.059 $\pm$ 0.168 & \textbf{1.050 $\pm$ 0.271} & 1.066 $\pm$ 0.104 & 1.270 $\pm$ 0.394 & 1.330 $\pm$ 0.545 \\
    Traffic & 0.178 $\pm$ 0.041 & 0.203 $\pm$ 0.059 & \textbf{0.404 $\pm$ 0.211} & 0.459 $\pm$ 0.276 & 0.458 $\pm$ 0.375 & 1.266 $\pm$ 1.473 \\
    \bottomrule
    \end{tabular}
    \caption{TimeMMD normalized MSE by series, reported as mean $\pm$
    descriptive standard deviation over downstream models and horizons. Lower is better.
    Safe-Num is the numeric-only ablation. Bold marks the best synthetic model
    in each row.}
    \label{tab:timemmd_norm_mse_domain_model}
    \end{table*}

\section{ABCD Case Study Details}
\label{app:abcd-details}

Appendix~\ref{app:abcd-data-generation} defines the ABCD data contract, generated
schema, and model configuration. Appendix~\ref{app:abcd-enrichment-eval}
documents low-support enrichment, the matched-duplication control, and downstream
evaluation. Appendix~\ref{app:abcd-icl} reports the in-context learning and
published-results checks. Appendix~\ref{app:abcd-replay-audit} defines the replay
and membership-inference audits and lists the operating-point configurations.

\subsection{Dataset, Schema, and Generation}
\label{app:abcd-data-generation}

The dataset contract fixes the official splits, task construction, and generated
fields. The generation configuration then records the adapter, sequence budget,
output counts, and disabled safeguards.

\paragraph{Dataset contract}

We use ABCD v1.1~\citep{chen2021abcd} and preserve the official train,
development, and test splits. The train split contains 8,034 conversations and
176,434 events. Development contains 1,004 conversations and 22,380 events.
Test contains 1,004 conversations and 22,169 events. Training uses only the
official train split, and final evaluation uses the untouched official test
split. The corrected T5 adapter produces 29,190 real AST training rows and
113,209 real CDS training rows. The corresponding development and test views
contain 3,684 and 3,608 AST rows, and 14,288 and 14,156 CDS rows.

AST predicts the next action and its associated value. CDS predicts intent,
next-step type, action, value, and response rank over an ordered set of 100
candidates. All four T5 training conditions share the causal-prefix
representation, action-value normalization, and response-candidate contract.

\paragraph{Generation configuration}

The synthetic-data input contains the complete 176,434-event ABCD training
split grouped by conversation and ordered by event position. Each row retains
utterance or action content, workflow annotations, response candidates, and the
conversation and event-position identifiers needed for the
downstream tasks.

The executed model is SmolLM3-3B~\citep{huggingface2025smollm3} with an
unquantized RS-LoRA~\citep{hu2022lora} adapter. Its rank and alpha are 32, and
it covers all attention projections. Training runs for \reviewedit{two epochs}, or 304
optimizer steps, with micro-batches of one, eight-step gradient accumulation, a
$5\times10^{-4}$ cosine-decayed learning rate, and 5\% warm-up. Each example
contains one complete conversation with at most 75 records and a 12,192-token
per-example budget.

Generation uses temperature 0.9, top-$p$ 1.0, and no real prefill records. The
base request is 176,434 rows and emits 176,637. The pool request is 300,000
rows and emits 300,258. The 176,637 emitted rows form 7,306 complete generated
groups for downstream reconstruction. Library-internal validation rejects
malformed JSON, missing required fields, and invalid categorical values. The
audited pool call reports a 92.09\% valid-record fraction and a 90.68\%
valid-record-token fraction. Differential privacy and PII replacement are
disabled for this study.

\subsection{Enrichment and Downstream Evaluation}
\label{app:abcd-enrichment-eval}

This subsection first explains how generated low-support examples and the
matched-duplication control are constructed. It then specifies the T5 training
contract, uncertainty calculation, and primary absolute results.

\paragraph{Enrichment construction}

The raw synthetic corpus produces 28,581 T5 AST examples and 111,563 T5 CDS
examples. We identify eleven actions with
fewer than 300 representable raw-synthetic AST examples. The enriched and duplicated conditions each add 4,160 selected prefixes as new groups and contain 11,466 groups. Enriched \systemname{} produces 44,158
T5 AST examples and 153,323 T5 CDS examples. Duplicated \systemname{} produces
45,611 T5 AST examples and 154,986 T5 CDS examples. Counts differ because a
selected prefix can contain actions beyond the targeted action. The
per-action selection budgets remain matched.

\paragraph{Downstream evaluation}

The primary downstream study uses a pinned T5-Small
model~\citep{raffel2020t5} and the Workflow Discovery
implementation~\citep{elhattami2023workflow}. AST and CDS are trained for 14 and 21 epochs with a
learning rate of $5\times10^{-5}$, linear decay, 500 warm-up steps, and an
effective global batch size of 16 across four GPUs. Maximum source and target
lengths are 1,024 and 256 tokens. Greedy decoding uses one beam.

The experiment contains 24 independently trained cells across two tasks, four
training conditions, and seeds 2026, 2027, and 2028. Results are reported as
the mean and sample standard deviation across seeds. Pairwise effects use 2,000
bootstrap replicates. AST uses paired test-row resampling because the released
AST evaluation file does not contain conversation identifiers, so its intervals
do not model within-conversation dependence. CDS uses paired conversation-cluster
resampling.

The corrected adapter snapshots the real causal prefix at each action and
applies the same released action-value delexicalization rule to real and
synthetic targets. These corrections remove the real-versus-synthetic context
and target mismatch in the superseded adapter. No semantic-quality filter is
applied to the synthetic training examples. Three malformed action-value
serializations remain as free text, while checks found no structurally dropped
rows, unknown actions, missing candidate sets, or missing response-bank IDs.

Table~\ref{tab:abcd-utility} reports the absolute T5 results. Generated
enrichment has a higher mean than matched duplication on all nine measures.

\begin{table*}[t]
\centering
\footnotesize
\setlength{\tabcolsep}{4pt}
\begin{tabular}{lrrr}
\toprule
\textbf{Training data} & \textbf{Action} & \textbf{Value} & \textbf{Joint} \\
\midrule
\multicolumn{4}{l}{\textit{Action State Tracking}} \\
Real only & $85.03 \pm 0.15$ & $83.19 \pm 0.24$ & $80.13 \pm 0.16$ \\
Raw \systemname{} & $82.81 \pm 0.18$ & $79.75 \pm 0.15$ & $76.46 \pm 0.08$ \\
Enriched \systemname{} & $83.69 \pm 0.11$ & $80.62 \pm 0.20$ & $77.44 \pm 0.20$ \\
Duplicated \systemname{} & $83.37 \pm 0.32$ & $80.47 \pm 0.27$ & $77.21 \pm 0.31$ \\
\bottomrule
\end{tabular}

\vspace{4pt}

\begin{tabular}{lrrrrrr}
\toprule
\textbf{Training data} & \textbf{Intent} & \textbf{Next step} & \textbf{Action} &
\textbf{Value} & \textbf{Recall@1} & \textbf{Cascade} \\
\midrule
\multicolumn{7}{l}{\textit{Cascading Dialogue Success}} \\
Real only & $85.77 \pm 0.08$ & $97.36 \pm 0.01$ & $84.87 \pm 0.13$ & $65.09 \pm 0.27$ & $26.24 \pm 0.15$ & $12.71 \pm 0.04$ \\
Raw \systemname{} & $82.33 \pm 0.29$ & $97.36 \pm 0.02$ & $83.13 \pm 0.12$ & $61.07 \pm 0.19$ & $22.85 \pm 0.20$ & $10.86 \pm 0.11$ \\
Enriched \systemname{} & $82.39 \pm 0.33$ & $96.74 \pm 0.02$ & $81.67 \pm 0.15$ & $60.87 \pm 0.21$ & $24.32 \pm 0.29$ & $11.19 \pm 0.11$ \\
Duplicated \systemname{} & $82.35 \pm 0.66$ & $96.72 \pm 0.02$ & $81.40 \pm 0.35$ & $60.51 \pm 0.13$ & $24.05 \pm 0.13$ & $11.11 \pm 0.15$ \\
\bottomrule
\end{tabular}
\caption{T5-Small performance on the official real ABCD test split. Values are
    percentages reported as mean $\pm$ sample standard deviation across seeds
    2026--2028. Each model is
    trained on real data or one of three synthetic-only conditions. Synthetic
    downstream training uses no real training rows. Raw denotes base generation.
    Enriched appends generated conversations selected for low-support actions,
    while Duplicated appends matched resampled conversations.}
\label{tab:abcd-utility}
\end{table*}

\subsection{Diagnostic Analyses}
\label{app:abcd-icl}

Two analyses test whether the primary findings depend on adapter training or an
exact reproduction of published absolute scores. They comprise a
conversation-level in-context learning control and a published-results
comparison.

\paragraph{Conversation-level in-context learning}

Because it is unknown whether ABCD appeared in the SmolLM3-3B pretraining
corpus, we compare adapter training with zero-, one-, and four-shot generation
from the same backbone. No model parameters are updated in the in-context
learning conditions, and each demonstration is one complete ABCD training
conversation. We cap the experiment at four shots because complete-conversation
demonstrations approach the 12,192-token context limit. Four-shot prompts reach
9,211 tokens, and 2.58\% require budget-aware resampling. T5-Small AST and CDS
models use the same downstream contract and untouched real test split as the
main study. Every result is the mean of three completed training trials.

\begin{table*}[t]
\centering
\small
\setlength{\tabcolsep}{4pt}
\begin{tabular}{llrrrrr}
\toprule
Task & Measure & Real only & \shortstack{Adapter-trained\\synthetic} & Zero-shot & One-shot & Four-shot \\
\midrule
AST & Action accuracy & 85.03 & 82.81 & 1.81 & 9.69 & 7.66 \\
AST & Value accuracy & 83.19 & 79.75 & 10.18 & 20.70 & 19.57 \\
AST & Joint accuracy & 80.13 & 76.46 & 0.95 & 9.17 & 7.62 \\
\midrule
CDS & Intent accuracy & 85.77 & 82.33 & 17.58 & 77.91 & 57.40 \\
CDS & Next-step accuracy & 97.36 & 97.36 & 70.24 & 93.34 & 94.68 \\
CDS & Action accuracy & 84.87 & 83.13 & 1.75 & 13.47 & 9.34 \\
CDS & Value accuracy & 65.09 & 61.07 & 7.97 & 22.33 & 18.96 \\
CDS & Recall@1 & 26.24 & 22.85 & 1.73 & 12.48 & 10.69 \\
CDS & Cascading score & 12.71 & 10.86 & 0.10 & 2.36 & 2.33 \\
\midrule
Utility & AST retention (\%) & 100.00 & 95.42 & 1.19 & 11.45 & 9.51 \\
Utility & CDS retention (\%) & 100.00 & 85.44 & 0.76 & 18.54 & 18.33 \\
Utility & Combined retention (\%) & 100.00 & 90.43 & 0.97 & 14.99 & 13.92 \\
\bottomrule
\end{tabular}
\caption{ABCD downstream utility with adapter training and in-context
    generation. Accuracy, score, and retention entries are percentages averaged
    over three trials. Retention normalizes AST joint and CDS cascading to the corresponding real-only result,
    and combined retention is their unweighted mean.}
\label{tab:abcd-icl-utility}
\end{table*}

One-shot generation is the strongest in-context condition. Four-shot generation
is not uniformly worse because it produces fewer loops and malformed actions,
but it shows stronger conversation-level inconsistency. Compared with one-shot,
four-shot generation increases multi-intent conversations from 8.1\% to 28.0\%
and intent-distribution divergence from 0.020 to 0.059 bits, while reducing AST
action examples from 23,761 to 17,187. Its median prompt is also longer (6,718
versus 1,713 tokens), and 2.58\% of prompts require token-budget resampling.
These patterns suggest interference among unrelated demonstrations and coincide
with lower CDS intent accuracy (57.40\% versus 77.91\%) and AST joint accuracy
(7.62\% versus 9.17\%). CDS cascading is effectively tied (2.33\% versus
2.36\%), and combined utility retention is 13.92\% versus 14.99\%. Adapter training retains substantially more
utility across both tasks.

\paragraph{Comparison with published results}

The training recipe follows the published Workflow Discovery T5-Small
configuration~\citep{elhattami2023workflow} for model size, epochs, learning
rate, effective batch size, and sequence lengths. The first three CDS prediction
heads are closest to the published results, while the remaining CDS measures
and all AST measures retain material discrepancies.
Internal real-versus-synthetic comparisons remain controlled because every
condition uses the same corrected implementation and test contract.

\begin{table}[!ht]
\centering
\small
\setlength{\tabcolsep}{4pt}
\begin{tabular}{llrr}
\toprule
\textbf{Task} & \textbf{Metric} & \textbf{Published} & \textbf{Ours} \\
\midrule
AST & Action & 89.10 & 85.03 \\
AST & Value & 89.20 & 83.19 \\
AST & Joint & 87.90 & 80.13 \\
\midrule
CDS & Intent & 85.70 & 85.77 \\
CDS & Next step & 99.50 & 97.36 \\
CDS & Action & 85.90 & 84.87 \\
CDS & Value & 75.10 & 65.09 \\
CDS & Recall@1 & 40.70 & 26.24 \\
CDS & Cascade & 38.30 & 12.71 \\
\bottomrule
\end{tabular}
\caption{Published T5-Small percentages from Workflow
Discovery~\citep{elhattami2023workflow} and our corrected real-only
implementation.}
\label{tab:abcd-published-comparison}
\end{table}

\subsection{Exposure Audits and Operating Points}
\label{app:abcd-replay-audit}

This subsection defines exact rare-entity and linked-dialogue replay, reports the
operating-point sweep, and details row- and conversation-level membership
inference.

\paragraph{Replay definitions and sweep}

Exact rare-entity replay measures how often a rare entity from the training data reappears verbatim in the synthetic data after normalization. Linked-dialogue replay measures the percentage of synthetic dialogues in which rare entities that appeared together in a training dialogue also appear together.

The default \reviewedit{two-epoch} SmolLM audit finds exact replay for 3.30\% of extracted
rare-entity occurrences and linked replay in 2.60\% of synthetic dialogues. The
corresponding Mistral-7B rates are 2.86\% and 2.31\%. Neither audit finds an
exact copy of a complete training conversation. Across the twelve related
sweep settings, linked replay ranges from 0.61\% to 3.15\%, while
utility retention ranges from 67.4\% to 83.6\%. Table~\ref{tab:abcd-operating-point-sweep} lists the complete configurations and results for the twelve sweep settings and two backbone references.

\begin{table}[!ht]
\centering
\scriptsize
\setlength{\tabcolsep}{1.15pt}
\begin{tabular}{@{}lcrrrrrr@{}}
\toprule
\textbf{Setting} & \textbf{LR} &
\shortstack{\textbf{LoRA}\\\textbf{rank}} & \textbf{WD} &
\textbf{Epochs} & \textbf{Temp.} &
\shortstack{\textbf{Utility}\\\textbf{retention (\%)}} &
\shortstack{\textbf{Linked}\\\textbf{replay (\%)}} \\
\midrule
\multicolumn{8}{@{}l}{\textit{Comparable SmolLM3-3B sweep}} \\
S1  & $5\!\times\!10^{-4}$ & 32 & .01 & 1.0 & .9 & 83.40 & 3.15 \\
S2  & $5\!\times\!10^{-4}$ & 32 & .01 & 1.0 & 1.1 & 78.24 & 0.99 \\
S3  & $1\!\times\!10^{-4}$ & 32 & .01 & 1.0 & .9 & 69.97 & 1.04 \\
S4  & $5\!\times\!10^{-4}$ & 16 & .01 & 1.0 & .9 & 77.48 & 2.04 \\
S5  & $5\!\times\!10^{-4}$ & 32 & .05 & 1.0 & .9 & 83.64 & 2.61 \\
S6  & $5\!\times\!10^{-4}$ & 32 & .01 & 0.5 & .9 & 75.84 & 1.53 \\
S7  & $1\!\times\!10^{-4}$ & 32 & .01 & 1.0 & 1.0 & 67.42 & 0.63 \\
S8  & $5\!\times\!10^{-4}$ & 16 & .01 & 1.0 & 1.0 & 75.28 & 1.06 \\
S9  & $5\!\times\!10^{-4}$ & 32 & .05 & 1.0 & 1.0 & 81.73 & 1.69 \\
S10 & $5\!\times\!10^{-4}$ & 32 & .01 & 0.5 & 1.0 & 73.72 & 0.61 \\
S11 & $1\!\times\!10^{-4}$ & 32 & .01 & 2.0 & .9 & 80.06 & 2.43 \\
S12 & $1\!\times\!10^{-4}$ & 32 & .01 & 2.0 & 1.0 & 78.20 & 1.96 \\
\midrule
\multicolumn{8}{@{}l}{\textit{Default model references}} \\
Ref-S & $5\!\times\!10^{-4}$ & 32 & .01 & 2.0 & .9 & 90.43 & 2.60 \\
Ref-M & $1\!\times\!10^{-4}$ & 32 & .01 & 2.0 & .9 & 89.91 & 2.31 \\
\bottomrule
\end{tabular}
\caption{ABCD operating-point
configurations and results. LR is the learning rate, LoRA is Low-Rank
Adaptation, WD is weight decay, and Temp. is generation temperature. Utility
retention averages normalized AST joint accuracy and CDS.
Linked replay reports the percentage of synthetic dialogues containing an
exactly replayed relationship among rare training entities. Ref-S is the
default SmolLM3-3B, and Ref-M is the Mistral-7B.}
\label{tab:abcd-operating-point-sweep}
\end{table}

\paragraph{Release-corpus membership inference}
\label{app:abcd-mia}

We conduct post-hoc release-corpus membership inference attacks at the
conversation and row levels. ABCD training examples are members, and
official development examples are non-members. The raw SmolLM-generated
\systemname{} corpus is the attack reference. The official test split is never
accessed. The attack evaluates whether members are systematically closer to the
released synthetic corpus than non-members.

\paragraph{Conversation-level attack}
Each complete dialogue is one attack example. Every development dialogue is
matched without replacement to a training dialogue with the same intent and
similar event, action, and token counts. This produces 1,004 balanced pairs.
Utterances are encoded with frozen Sentence-BERT~\citep{reimers2019sentencebert}
all-MiniLM-L6-v2 embeddings. Mean- and maximum-pooled turn embeddings
retrieve the ten nearest synthetic conversations. The attack features measure
the following properties.

\begin{itemize}
    \item Semantic and turn-alignment similarity
    \item Character 5-gram overlap
    \item Speaker, event, and action-sequence similarity
    \item Dialogue-length and action-count similarity
    \item Exact entity and entity-linkage overlap
\end{itemize}

A standardized logistic-regression attack uses five-fold outer cross-fitting
and four-fold inner cross-validation over regularization values. Matched pairs
always remain in the same fold. We repeat the matching procedure across five
seeds. Confidence intervals use 2,000 matched-pair bootstrap samples. The
conversation-level result is AUC $=0.5460$, 95\% CI $[0.5240, 0.5680]$.

\paragraph{Row-level attack}
Each canonical utterance or action event is one attack example. Conversation
pairs are first constructed as above. Rows are then matched without replacement
within each conversation pair. Matching first uses exact speaker, event-type,
and action strata, followed by nearest matching on relative position, token
count, and prior-action count. The 19,914 resulting pairs cover 88.98\% of
development rows.

The ten nearest synthetic rows are retrieved for each row using frozen MiniLM
embeddings. The attack features measure the following properties.

\begin{itemize}
    \item Semantic and character 5-gram similarity
    \item Speaker, event, action, intent, and position similarity
    \item Token-count and prior-action similarity
    \item Exact entity and entity-linkage overlap
\end{itemize}

The development field \texttt{action\_value\_count} is unavailable and is
excluded to prevent schema-derived membership leakage. Rows are the attack
examples, but cross-validation and bootstrap resampling are clustered by complete
matched conversation pairs. This prevents rows from the same dialogue from
crossing folds or being treated as statistically independent. The row-level
result is AUC $=0.5010$, 95\% CI $[0.4953, 0.5067]$. AUC values near 0.5 indicate
chance-level separation, while the conversation-level interval indicates modest
train/non-train separation under this attack.

\end{document}